\documentclass[10pt,twocolumn,letterpaper]{article}

\usepackage[pagenumbers]{cvpr} % arXiv

\usepackage{multirow}
\usepackage{makecell}
\usepackage{framed}
\newcommand{\sys}{StreamDelta\xspace}
\newcommand{\x}{$\times$\xspace}

\definecolor{cvprblue}{rgb}{0.21,0.49,0.74}
\usepackage[pagebackref,breaklinks,colorlinks,allcolors=cvprblue]{hyperref}

\def\confName{CVPR}
\def\confYear{2027}

\title{StreamDelta: Computing Only What Changes in Streaming Video LLMs}

\author{Yuhua Wen$^{1,2}$, Wenxin Fu$^{1}$, Jingwei Zhao$^{1}$, Yanbai Xiong$^{1}$, Yingming Gao$^{1}$, Ya Li$^{1}$\\[3pt]
{\normalsize $^{1}$Beijing University of Posts and Telecommunications\quad $^{2}$Zhongguancun Academy}}

\begin{document}
\maketitle
\begin{abstract}
Streaming video LLMs re-encode every frame and prefill every visual token, so an always-on camera costs the same whether or not anything in front of it changes.
Yet most of each frame has been seen before: in surveillance streams a median of 6\% of the frame changes from one second to the next.
Token dropping and feature caching remove part of this work, but both still pay a fixed amount of computation for every frame.
We present \sys, a training-free system that makes the per-frame cost of a streaming video LLM proportional to visual change.
A pixel-space detector finds the changed regions, an incremental vision encoder recomputes only these regions against cached keys and values, and the language model appends only the changed tokens at their full-frame multimodal positions.
Because such appends are small and vary in size, we make padding inert in the Gated DeltaNet recurrence of hybrid LLMs, so that appends of any size replay from CUDA graphs and batch across streams.
On surveillance video, \sys raises the median per-video throughput of Qwen3.5-4B by 3.2\x and lets one H100 serve 64 real-time streams instead of 26, with accuracy statistically unchanged on four of five benchmarks and within 1.5\% on the fifth.
It outperforms token dropping and feature caching re-implemented in the same executor: at equal accuracy, it runs about twice as fast.
\end{abstract}

\section{Introduction}
\label{sec:intro}

Video LLMs are increasingly deployed as \emph{always-on} assistants that watch security cameras, hospital monitors, a user's screen, or a robot's work cell, and answer questions about what happened at any moment.
Streaming video LLMs~\cite{chen2024videollmonline,zhang2024flashvstream,di2025rekv,xiong2025streamingvlm,yao2025timechatonline} serve this setting by ingesting the video incrementally.
Each one-second clip, which we call a \emph{tube}, is encoded by the vision transformer (ViT), and its visual tokens are prefilled into the KV cache of the language model, so that a question can be answered from the cached state without reprocessing the past.

\begin{figure}[t]
  \centering
  \includegraphics[width=\linewidth]{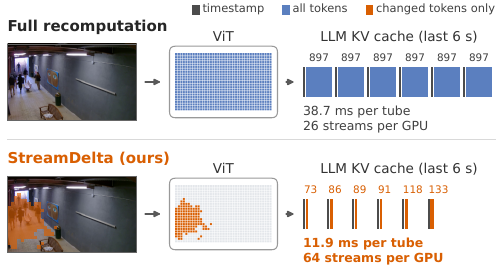}
  \vspace{-6mm}
  \caption{\textbf{Computing only what changed.} Full recomputation (top) encodes and appends all 897 tokens of every one-second tube; \sys (bottom) recomputes and appends only the changed tokens (orange). Numbers above the cache: tokens appended per tube. Timings: medians over 148 surveillance videos (Qwen3.5-4B, H100).}
  \label{fig:teaser}
  \vspace{-4mm}
\end{figure}

This loop costs the same for every tube, whatever the tube contains.
On an H100, the ViT and the prefill of a 720p tube take about 39\,ms for Qwen3.5-4B~\cite{qwen35}, and because this per-stream cost stays constant under batching, one GPU sustains only about 26 real-time streams.
Most of this work encodes pixels that the model has already seen: in our surveillance videos, a median of only 6\% of the frame changes between consecutive tubes (\cref{fig:teaser}, \cref{sec:motivation}).
We therefore ask whether the cost of a streaming video LLM can follow the change in the scene rather than the size of the frame.

Existing methods remove part of this redundant work.
The differential token drop (DTD) of TimeChat-Online~\cite{yao2025timechatonline} discards visual tokens that resemble the previous frame before prefill, which removes most of the LLM work on static video.
ViT feature caching~\cite{stc2025,reusevit2025,dutson2023eventful} reuses encoder work for tokens that look similar in feature space.
Both keep a fixed cost per tube.
DTD still runs the full ViT on every tube, which caps its gain at 1.5--1.7\x in our executor, and feature caching updates a fixed fraction of tokens or re-encodes a reference frame at fixed intervals, so neither becomes cheaper as the scene grows quieter.
These methods also target window-attention ViTs and pure-attention LLMs, whereas current models pair all-global ViTs with hybrid LLMs that interleave linear attention (Gated DeltaNet~\cite{yang2025gdn}) with full attention~\cite{qwen35}, and few of them report the wall-clock latency and streams per GPU that a deployment pays for.

We present \sys, a training-free system that computes only what changes (\cref{fig:method}).
Change has to be measured in pixel space, because ViT features fluctuate even when the pixels are identical (\cref{sec:noise}); \sys compares each region with its own reference frame, so that slow changes accumulate until they cross the threshold.
The changed regions then pass through an incremental encoder, whose queries attend to the cached keys and values of every region.
On windowed encoders this reuse is exact up to the first global layer; in an all-global ViT it is an approximation, since a clean token would also attend to the new ones.
Because the LLM now receives only part of each frame, \sys appends every changed token at the position it would occupy in the full frame, and evicts superseded copies first while keeping the history span of full recomputation.
What remains is a few dozen tokens per tube, too few to amortize fixed costs such as kernel launches.
Our CUDA-graph executor therefore makes padding inert in the Gated DeltaNet recurrence and replays appends of any size from captured graphs, batched across streams.
Unlike DTD and STC~\cite{stc2025}, which judge per token whether its feature looks new, \sys judges per region whether its pixels changed and carries that decision through both the ViT and the LLM, so its cost falls with the amount of change.

On 148 surveillance videos, \sys raises the median per-video throughput by 3.18\x on Qwen3.5-4B and 3.53\x on Qwen3.5-9B, and one H100 serves 64 real-time 4B streams instead of 26, while accuracy stays statistically unchanged on four of five benchmarks; on SurveillanceVQA, the 4B and 9B models keep 98.5\% and 96\% of the full-computation score.
At the same accuracy, \sys is about twice as fast as DTD and STC re-implemented in the same executor, because both still pay a fixed amount of work for every tube.
\sys makes no assumption about the camera, and its gain follows how much of the frame changes (\cref{fig:e2e}).
The gain is largest on fixed cameras and screens, the typical sources of always-on streams, reaches 1.4\x in robot work cells (\cref{sec:robot}), and never turns into a slowdown, because a tube in which every region changes costs one full pass.

\section{Related Work}
\label{sec:related}

% Fig.~\ref{fig:dirty} 在此定义，使其落在第 3 页顶部（figure* 最早出现在定义页的下一页）
\begin{figure*}[t]
  \centering
  \begin{subfigure}[t]{0.33\textwidth}\centering\includegraphics[width=\linewidth]{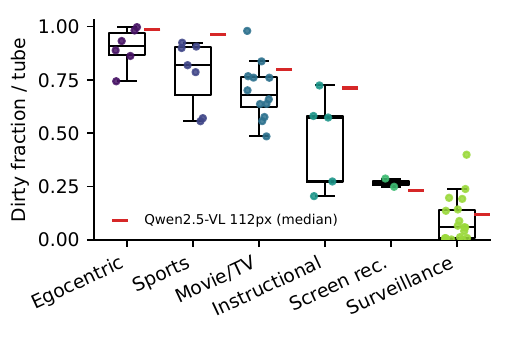}\caption{Dirty fraction per video}\end{subfigure}\hspace{6mm}%
  \begin{subfigure}[t]{0.33\textwidth}\centering\includegraphics[width=\linewidth]{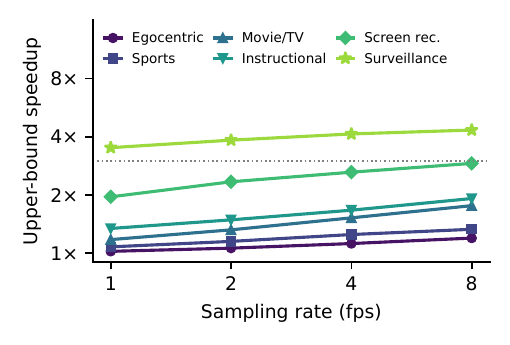}\caption{Upper bound vs.\ frame rate}\end{subfigure}
  \vspace{-2mm}
  \caption{\textbf{The room for speedup is set by how much a stream changes.} (a) Fraction of 32-px units that change per one-second tube (Qwen3.5 granularity); red ticks show Qwen2.5-VL 112-px window medians. (b) Cost-model upper bound on end-to-end speedup (Qwen3.5, median per scene); the dotted line marks 3\x.}
  \label{fig:dirty}
  \vspace{-2mm}
\end{figure*}

\subsection{Streaming Video LLMs and Memory}
\label{sec:related-streaming}
Streaming video LLMs differ in how they organize incoming frames and maintain context. VideoLLM-online~\cite{chen2024videollmonline} interleaves frame tokens with responses, while Flash-VStream~\cite{zhang2024flashvstream} summarizes past frames in a compact memory and ReKV~\cite{di2025rekv} retrieves question-relevant video KV states.
StreamingVLM~\cite{xiong2025streamingvlm} bounds the active context with attention sinks and a sliding window, whereas TimeChat-Online~\cite{yao2025timechatonline} drops tokens redundant with the previous frame.
Position-independent KV caching methods, such as CacheBlend~\cite{yao2025cacheblend} and Kamera~\cite{kamera2026}, reuse KV states of previously encoded chunks across requests and positions, avoiding the re-encoding of old content. 
These methods mainly manage which visual context the LLM retains or retrieves; \sys exploits temporal redundancy across consecutive tubes to avoid recomputing unchanged regions.

\subsection{Visual Redundancy and Computation Reuse}
\label{sec:related-reuse}

Existing methods reduce visual computation either within an input or across frames. ToMe~\cite{bolya2023tome}, FastV~\cite{chen2024fastv}, and VisionZip~\cite{yang2025visionzip} reduce token redundancy within an input. 
Across frames, Eventful Transformers~\cite{dutson2023eventful} recomputes tokens whose activations change beyond a threshold, while D\'ej\`a Vu~\cite{reusevit2025} learns which ViT computations to reuse in an offline video query engine. STC~\cite{stc2025} targets streaming video LLMs: its Cacher fully encodes a reference frame every few frames and updates a fixed fraction of tokens in between, while its Pruner retains a fixed fraction of the most novel tokens before the LLM.
CodecSight~\cite{codecsight2026} uses codec motion vectors to select patches and refresh the KV states of overlapping windows, with approximate RoPE positions.

These methods base token reduction or computation reuse on token redundancy, model activations, learned predictors, codec motion, or fixed token fractions. \sys instead makes per-tube computation track measured pixel change and preserves exact positions. CodecSight has no public code, so we do not compare with it directly.

\subsection{Serving Systems and Variable-Length Appends}
\label{sec:related-serving}

Serving systems address memory use and inference scheduling.
StreamingLLM~\cite{xiao2024streamingllm} bounds KV-cache memory with attention sinks and recent tokens; vLLM~\cite{kwon2023vllm} pages the KV cache and batches requests; ViCoStream~\cite{vicostream2026} overlaps the stages of streaming inference. These systems do not address variable-length visual appends.

Qwen3.5~\cite{qwen35} interleaves full-attention layers with Gated DeltaNet layers, whose recurrent states must be preserved~\cite{yang2025gdn,yang2024fla}. CUDA-graph replay requires fixed input shapes, so variable-length appends must be padded without changing these states. Efficient serving must also batch appends across streams. To our knowledge, prior work has not addressed these requirements together.

\sys addresses this gap with graph-based execution that preserves Gated DeltaNet states under padding and batches variable-length appends across streams. We detail this design in \cref{sec:executor,sec:batch}.

\section{How Much of a Stream Changes?}
\label{sec:motivation}

To quantify the opportunity for change-driven computation, we analyze 50 videos spanning six scene types: egocentric, sports, movie/TV, instructional, screen recordings, and surveillance.
The first five types come from CG-Bench and OmniVideoBench; the surveillance videos come from MEVA~\cite{corona2021meva}. We sample all videos at 2\,fps and resize them to 720p.
We measure change at each model’s encoder granularity: 32-px units for Qwen3.5-4B~\cite{qwen35} and 112-px windows for Qwen2.5-VL-7B~\cite{bai2025qwen25vl}.
A region is \emph{dirty} if it differs from its reference frame by more than $\tau=8/255$ (\cref{sec:detect}).

Across the sample, median dirty fractions vary by more than an order of magnitude, from 0.91 in egocentric video, where camera motion changes nearly the entire frame, to 0.06 in surveillance, where fixed cameras leave most regions unchanged (\cref{fig:dirty}a, \cref{tab:bound}).
Sports, movies, and instructional videos fall between these extremes (0.82, 0.68, and 0.57), as do screen recordings (0.27), where changes cluster around scrolling and typing.
In surveillance, Qwen2.5-VL’s 112-px windows are dirty more often than Qwen3.5’s 32-px units (0.12 vs. 0.06); the 148 videos in the end-to-end evaluation have a median of 0.048 (\cref{sec:e2e}).
These results show that the opportunity for change-driven computation depends on both scene content and encoder granularity.

Dirty fraction alone does not determine speedup, since both incremental ViT and LLM appends incur fixed and per-token costs. At a 15k-token context, operator-fused graph-executor measurements for Qwen3.5 at 720p fit the following cost model:
\begin{equation}
\begin{aligned}
T_{\text{ViT}}(n) &\approx 2.5 + 0.013n\ \text{ms},\\
T_{\text{LLM}}(n) &\approx 5.1 + 0.019n\ \text{ms}.
\end{aligned}
\label{eq:cost}
\end{equation}
A full ViT pass takes 13.5\,ms; the cost-model fit error is at most 0.9\,ms, and the measured LLM floor is 6.1\,ms. For each measured dirty-token count, we divide the full-pass cost (a 13.5\,ms ViT pass plus an LLM append of all 897 tokens) by the corresponding incremental ViT-plus-LLM cost, then average the ratios to estimate the compute-only upper bound.

At 2\,fps, it reaches 2.34\(\times\) for our two screen recordings on Qwen3.5 and 2.99\(\times\) on Qwen2.5-VL, while remaining at 1.06--1.32\(\times\)
for egocentric, sports, and movie videos on Qwen3.5.
Increasing the sampling rate to 8\,fps raises the bound to 1.20\(\times\) for egocentric video and 1.76\(\times\) for movies, consistent with camera motion contributing more change than slow scene evolution.
Together, the scene-dependent speedup bounds and fixed-cost model motivate \sys to scale per-tube computation with visual change while keeping append overhead low enough to realize the savings.

\begin{table}[t]
\centering\small\setlength{\tabcolsep}{3.2pt}
\caption{\textbf{Dirty fraction and upper-bound speedup} (median per video, 720p, $\tau{=}8/255$). Qwen3.5 uses 32-px units; Qwen2.5-VL uses 112-px windows. Qwen3.5 bounds use the model in \cref{eq:cost}; Qwen2.5-VL bounds use the corresponding measured cost model. Bounds exclude preprocessing.}
\label{tab:bound}
\vspace{-2mm}
\resizebox{\linewidth}{!}{%
\begin{tabular}{lrrrrrrr}
\toprule
 & & \multicolumn{4}{c}{Qwen3.5-4B} & \multicolumn{2}{c}{Qwen2.5-VL-7B} \\
\cmidrule(lr){3-6}\cmidrule(lr){7-8}
Scene & \#vid & dirty & 1\,fps & 2\,fps & 8\,fps & dirty & 2\,fps \\
\midrule
Egocentric & 6 & 0.91 & 1.02\x & 1.06\x & 1.20\x & 0.99 & 1.01\x \\
Sports & 7 & 0.82 & 1.08\x & 1.15\x & 1.33\x & 0.96 & 1.03\x \\
Movie/TV & 12 & 0.68 & 1.18\x & 1.32\x & 1.76\x & 0.80 & 1.21\x \\
Instructional & 5 & 0.57 & 1.34\x & 1.49\x & 1.92\x & 0.71 & 1.33\x \\
Screen rec. & 2 & 0.27 & 1.96\x & 2.34\x & 2.91\x & 0.23 & 2.99\x \\
Surveillance & 18 & 0.06 & 3.51\x & 3.84\x & 4.33\x & 0.12 & 4.21\x \\
\bottomrule
\end{tabular}}
\vspace{-3mm}
\end{table}

\section{Method}
\label{sec:method}

\begin{figure*}[t]
  \centering
  \includegraphics[
  width=0.98\linewidth,
  height=0.85\textheight,
  keepaspectratio
]{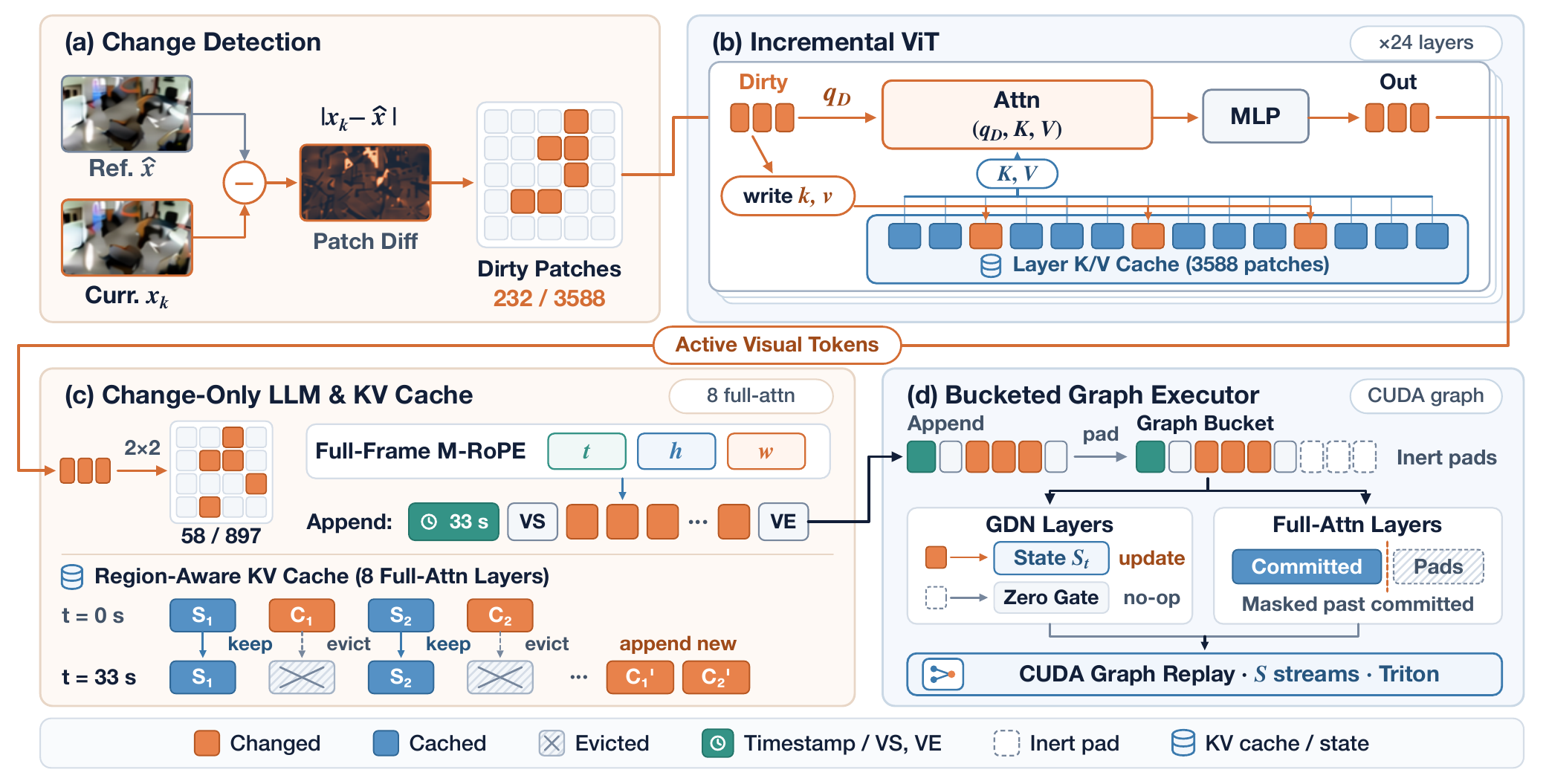}
  \vspace{-3mm}
  \caption{\textbf{\sys overview} on a Qwen3.5 tube which 58 of 897 units changed.
  (a) Pixel-space detection against per-unit references.
  (b) Only dirty patches pass through each ViT layer; their queries attend to cached K/V of all patches.
  (c) The LLM appends only changed tokens at their full-frame positions.
  (d) Inert padding lets appends of any size replay from CUDA graphs and batch across streams.}
  \label{fig:method}
  \vspace{-3mm}
\end{figure*}

We first review the structure of streaming video LLMs and then describe the four components of \sys (\cref{fig:method}); \cref{alg:step} in the supplement lists the work per tube.

\subsection{Preliminaries: streaming video LLMs}
\label{sec:prelim}
A video LLM couples a vision encoder with a decoder-only LLM.
The encoder embeds a tube as \(N\) patch tokens, each representing to a 16×16-pixel patch spanning both frames. These tokens pass through ViT layers: global attention lets each token attend to all \(N\) tokens, whereas window attention restricts attention to its window.
A merger then maps every 2$\times$2 patch group, \ie, every 32$\times$32-pixel \emph{unit}, to one visual token.
Patch embedding, MLPs, and the merger act on each token separately, so attention is the only operation that mixes information across regions.
The LLM reads text and visual tokens causally; \emph{prefill} stores the keys and values of new tokens in a KV cache, so later tokens attend to the cache instead of recomputing the history.
Multimodal RoPE (M-RoPE)~\cite{bai2025qwen25vl} gives each token a temporal, row, and column index $(t,h,w)$ that rotates its query and key.
A streaming model encodes every arriving tube and prefills it into the cache (an \emph{append}); a question is prefilled after the cached history and answered by decoding.
Appends recur every second for every stream, so they dominate the cost of always-on serving, and they are what \sys reduces.

\textbf{Models.}
Qwen3.5-4B~\cite{qwen35} uses a SigLIP-2-style ViT~\cite{tschannen2025siglip2} with 24 global-attention layers; a 736$\times$1248 tube has $N{=}46{\times}78{=}3588$ patches and 897 tokens.
Its LLM interleaves 24 Gated DeltaNet (GDN) layers~\cite{yang2025gdn}, which replace the KV cache with a fixed-size recurrent state updated by every token, with 8 full-attention layers.
A tube enters the LLM as ``\texttt{<$t$ seconds>}'', a vision-start token, its visual tokens, and a vision-end token.
Qwen2.5-VL-7B~\cite{bai2025qwen25vl} uses 112-px window attention (4×4 LLM tokens) in 28 of its 32 ViT layers. Layers 7, 15, 23, and 31 use global attention. Its LLM uses full attention and M-RoPE in absolute time. A 728×1288 tube yields 1196 tokens.
We write tube $k$ as $x_k\in[0,1]^{2\times3\times H\times W}$ and partition the frame into \emph{regions} $r$, the units (Qwen3.5) or windows (Qwen2.5-VL) at which each encoder can skip work.

\subsection{Change detection}
\label{sec:detect}
Because ViT features fluctuate even on identical pixels (\cref{sec:noise}), \sys decides what to recompute in pixel space.
For every patch $p$ of the current tube we compute the mean absolute difference between its pixels and the same pixels in the \emph{reference frame} $\hat x$ of the region that contains it:
\begin{equation}
\begin{aligned}
d_k(p) &= \tfrac{1}{|p|}\textstyle\sum_{u\in p}\bigl|x_k(u)-\hat x(u)\bigr|,\\
\text{dirty}(r) &= \bigl[\max_{p\in r} d_k(p) > \tau\bigr],
\end{aligned}
\label{eq:detect}
\end{equation}
where the sum runs over the pixels, channels, and both frames of the patch, and $\tau=8/255$.
Taking the maximum patch difference rather than the mean keeps small moving objects from being averaged away.
References are kept \emph{per region}: a dirty region's reference is overwritten with the current pixels, and clean regions keep theirs.
Comparing against this reference rather than against the previous tube catches slow changes, such as gradual lighting shifts or a slowly walking person, which stay below $\tau$ between consecutive tubes but accumulate against a fixed reference.

\subsection{Incremental vision encoder}
\label{sec:incvit}
Since attention is the only ViT operation that mixes regions (\cref{sec:prelim}), we recompute dirty tokens in full and keep the state of clean ones.
The encoder keeps, for every layer $l$, the keys $K^{l}$, values $V^{l}$, and output hidden states of all $N$ patches from the last time each patch was computed.
Let $\mathcal{D}$ be the patches of dirty regions.
In the all-global ViT of Qwen3.5, the dirty patches are embedded and pushed through all 24 layers.
In layer $l$, their keys and values are first written into the cache, and their queries then attend to the cached keys and values of \emph{all} $N$ patches,
\begin{equation}
h^{l+1}_i = h^{l}_i + \mathrm{Attn}\bigl(q^{l}_i, K^{l}_{1:N}, V^{l}_{1:N}\bigr) + \mathrm{MLP}(\cdot),\quad i\in\mathcal{D},
\label{eq:incvit}
\end{equation}
while clean patches $i\notin\mathcal{D}$ keep their cached $h^{l}_i$, $K^{l}_i$, and $V^{l}_i$.
The merged outputs of dirty patches then overwrite their cached tokens.
This lowers the cost per tube from $O(N^2)$ attention and $O(N)$ MLP work to $O(|\mathcal{D}|\,N)$ and $O(|\mathcal{D}|)$.

The computation is approximate, because in the full forward pass a clean patch would also attend to the new dirty patches, whereas here it keeps its state from the last time it was dirty.
When every patch is dirty, the computation reduces to the full forward pass, and is bit-identical in our implementation.
The error grows with the time a clean patch goes without recomputation; an optional full recompute every $R$ tubes bounds it (\cref{sec:errors}).
Windowed encoders such as Qwen2.5-VL's allow exact reuse in early layers.
A token in a window-attention layer attends only within its 112-px window, and since regions coincide with windows, the input of a clean window to layers 0--6 is unchanged and skipping it is exact.
From the first global layer (layer 7) on, clean tokens keep their cached state as above.

\subsection{Change-only LLM append}
\label{sec:append}
Sending only dirty tokens hands the LLM a partial frame, which must still read as the full frame it stands for: each token needs its full-frame position, and eviction must not discard static regions that were sent only once.
Each tube appends one block in the format of \cref{sec:prelim}, but with the tokens of its dirty regions only.
Every visual token keeps the position it would have in the full sequence.
In Qwen3.5, if the block of tube $k$ starts at $s_k$ and its timestamp has $m$ tokens, the token at grid row $a$ and column $b$ gets $(t,h,w)=(v_k,\,v_k{+}a,\,v_k{+}b)$ with $v_k=s_k{+}m{+}1$, and the next block starts $\max(\text{rows},\text{cols})$ positions later.
Positions thus do not depend on how many tokens are sent, and a partial block is exactly a subset of the full block.
For Qwen2.5-VL, $t$ is the tube's absolute time.

The KV cache has a fixed budget of 40k entries. If a block does not fit, we first evict superseded visual tokens, defined as tokens whose grid positions have newer copies, starting with the oldest. We fall back to FIFO only if this does not free enough space. This preserves the latest available copy at each position.

Change-only blocks are so small, however, that the budget is rarely reached.
The cache then keeps fragments from the start of the stream, while the full baseline keeps only its last $W_{\mathrm{h}}\approx45$ tubes, and on Qwen3.5 the model starts describing long-gone events (\cref{sec:history}).
We therefore also drop every entry older than $W_{\mathrm{h}}$ tubes \emph{except} the newest copy of each position, so that the model sees the baseline's time span plus a current view of static regions.
$W_{\mathrm{h}}$ is the number of full tubes that fit in the budget, so nothing is tuned.

GDN layers summarize the history in a fixed-size state that cannot be selectively evicted, so the budget covers only the eight full-attention layers.
A question is answered on a fork: we snapshot the GDN states and the cache length, append the question, decode, and restore the snapshot.

% Tab.~\ref{tab:acc} 提前定义，使其落在第 6 页顶部
\begin{table*}[t]
\centering\footnotesize\setlength{\tabcolsep}{3.5pt}
\caption{\textbf{\sys preserves accuracy on four of five benchmarks.} Differences are relative to full computation, with 95\% CIs (bootstrap; AUC: video-level bootstrap) or McNemar $p$. ``Inc.\ ViT'' sends all tokens to the LLM; ``+ change-only'' is the default \sys configuration. $^\dagger$Qwen2.5-VL AUC runs also reuse the KV cache across overlapping windows; KV reuse alone gives +.004 (UCF) and $-$.0031 (XD), so the XD drop is not due to the incremental ViT. As a reference for natural sensitivity, shifting the sampling grid by one frame changes the Qwen3.5 SVQA score by +0.002 [$-$.012, +.015].}
\label{tab:acc}
\vspace{-2mm}
\resizebox{\textwidth}{!}{%
\begin{tabular}{llccccccc}
\toprule
 & & \multicolumn{3}{c}{Qwen3.5-4B} & \multicolumn{3}{c}{Qwen2.5-VL-7B} \\
\cmidrule(lr){3-5}\cmidrule(lr){6-8}
Benchmark (scene, size) & Metric & Full & Inc.\ ViT & + change-only & Full & Inc.\ ViT & + change-only \\
\midrule
SurveillanceVQA (surv., 7272 Q) & judge 0--5 & 2.230 & $-$0.055 {\tiny[$-$.077,$-$.034]} & $-$0.034 {\tiny[$-$.059,$-$.009]} & 2.089 & $-$0.002 {\tiny[$-$.018,+.015]} & $-$0.012 {\tiny[$-$.037,+.014]} \\
UCF-Crime (surv., 290 v) & AUC & .8473 & +.004 {\tiny[$-$.011,+.026]} & +.002 {\tiny[$-$.014,+.021]} & .8630 & +.003$^\dagger$ {\tiny[$-$.010,+.018]} & -- \\
XD-Violence (movie/game, 800 v) & AUC & .9005 & $-$.0007 {\tiny[$-$.0016,+.0002]} & $-$.0010 {\tiny[$-$.0024,+.0002]} & .8994 & $-$.003$^\dagger$ (sig.) & -- \\
GUI-World (screen, 1767 Q) & acc.\ \% & 88.29 & 87.61 {\tiny($p$=.22)} & 88.46 {\tiny($p$=.83)} & 85.0 & 84.8 {\tiny($p$=.74)} & 84.4 {\tiny($p$=.34)} \\
OVO-Bench (bwd.\,+\,real-time, 1468 Q) & acc.\ \% & 58.51 & 58.17 {\tiny($p$=.54)} & 58.51 {\tiny($p$=1.0)} & 55.79 & 55.93 {\tiny($p$=.80)} & 55.65 {\tiny($p$=.85)} \\
\bottomrule
\end{tabular}}
\vspace{-3mm}
\end{table*}

\subsection{Graph executor for hybrid LLMs}
\label{sec:executor}
With a few dozen tokens per tube, kernel launches dominate: the HF implementation of Qwen3.5 takes 51\,ms per append whether it carries 44 or 897 tokens.
We re-implement both forward passes on static buffers and capture one CUDA graph per \emph{bucket} size, with sizes growing by a factor of 1.125 (at most 12.5\% padding).
Inputs are padded to the next bucket and the graph is replayed; all graphs are captured at start-up and share one memory pool.

Padding is only correct if pad tokens never change state that real tokens later read.
In the ViT, pads read and write a dummy cache row.
In full-attention layers, they follow the real tokens past the committed length, where the causal mask hides them and the next append overwrites them.
GDN layers are harder, because every token updates the recurrent state.
We place pads after the real tokens with write strength $\beta{=}0$ and decay $g{=}0$, which turns the delta-rule update into the identity,
\begin{equation}
\mathbf{S} \leftarrow e^{g}\,(I-\beta \mathbf{k} \mathbf{k}^{\top})\,\mathbf{S}+\beta \mathbf{k} \mathbf{v}^{\top} \;=\; \mathbf{S} ,
\end{equation}
and gather the state of the preceding length-4 causal convolution at the last \emph{real} token with a device-side index.
Token counts and cache lengths live in device tensors, so replays need no host synchronization.

Graphs remove launch overhead but not the work of many tiny kernels: an append of a handful of tokens still takes 9.4\,ms, of which 3.7k element-wise kernels take 3.6\,ms and 249 small GEMMs another 3.6\,ms.
We merge projections that share an input (the four GDN input projections, $q/k/v$, gate/up) and compile the RMSNorm-plus-residual, $q/k$-norm-plus-partial-RoPE, gating, and SiLU chains into fused Triton kernels, which lowers the fixed cost of every append (\cref{sec:exp}).

\subsection{Cross-stream batching}
\label{sec:batch}
A deployment serves many cameras, so $S$ streams advance in lock-step, one tube each per step.
The dirty patches of all streams form one variable-length ViT batch in which each stream's queries attend only to its own cached K/V, and full-attention layers use a paged KV cache with one region per stream.
GDN layers need more care, because fla's~\cite{yang2024fla} variable-length kernels compute chunk boundaries on the host and cannot be captured.
We therefore keep projections and MLPs on the packed tokens and scatter only the convolution and delta-rule core into a dense $[S, L_{\max}]$ layout, whose zero-filled pads are inert as above.
A step is thus two graph replays, and a cheap pre-scan of change detection decides which buckets to capture.

\section{Experiments}
\label{sec:exp}

\subsection{Setup}
We run Qwen3.5-4B, Qwen3.5-9B, and Qwen2.5-VL-7B-Instruct in bf16 on one H100 80\,GB, on 720p video at 2\,fps (448p for OVO-Bench).
We time after warmup, synchronize the GPU between stages, and report P50 and P99.
The full-recompute baseline uses the \emph{same} graph executor and operator fusion, so every speedup we report comes from incremental computation alone.
Operator fusion lowers the fixed cost of an LLM append from 9.4 to 6.3\,ms without changing the argmax (\cref{sec:supp_impl}).
We re-implement the DTD of TimeChat-Online~\cite{yao2025timechatonline} and STC~\cite{stc2025} inside the same executor; STC-Cacher with an update ratio of 1 is bit-identical to full computation.
On our shared machine, a Qwen3.5-4B video is re-timed if an NVML guard sees external GPU activity or its baseline P50 is more than 5\% off. Timing uses 50 tubes per video, whereas accuracy streams run up to 5\,min (86\% of SurveillanceVQA questions fall after the 45-tube history window).

We evaluate accuracy on five benchmarks that cover static and dynamic scenes.
\textbf{SurveillanceVQA}~\cite{svqa2025} (MEVA~\cite{corona2021meva} subset) has 7,272 open-ended questions on 148 streams, each asked at its end time; answers are scored with the official four-dimension prompts by a local Qwen3-VL-8B judge~\cite{bai2025qwen3vl}, with paired question-level bootstrap 95\% CIs.
\textbf{UCF-Crime}~\cite{sultani2018ucfcrime} and \textbf{XD-Violence}~\cite{wu2020xdviolence} use frame-level AUC under CodecSight's protocol~\cite{codecsight2026} (40-s windows, 8-s stride; prompt and scoring are our reconstruction).
\textbf{GUI-World}~\cite{chen2025guiworld} and \textbf{OVO-Bench}~\cite{li2025ovobench} (all backward-tracing and real-time-perception questions, streamed up to the question time; forward-active tasks test response timing rather than visual computation) are multiple-choice, scored by option-letter logits with McNemar tests.

\subsection{Accuracy}
\label{sec:acc}
\sys preserves accuracy on four of the five benchmarks (\cref{tab:acc}): on Qwen3.5, UCF-Crime, XD-Violence, GUI-World, and OVO-Bench are all within noise of full computation.
OVO-Bench (median dirty fraction 0.89) and XD-Violence mainly show that high-change video does not regress; the low-change regime is tested by SurveillanceVQA and UCF-Crime.
SurveillanceVQA is the exception, with a small but significant drop: the approximate ViT alone loses 0.055 and the default configuration 0.034, for different reasons (\cref{sec:errors}).
The judge is repeatable, and a second judge from another family, Gemma-4-31B~\cite{gemma4}, rates the default loss about twice as large (3.1\%) but agrees on every comparison between methods (\cref{sec:supp_judge}).
On Qwen2.5-VL, exact reuse in layers 0--6 keeps the ViT deviation at $-$0.002.
On Qwen3.5-9B, the approximate ViT alone loses about as much as on the 4B model ($-$0.043).
The default configuration loses more, 4\% of the full score ($-$0.094 [$-$.120, $-$.067]), again mostly on near-static videos.
Refreshing the ViT and LLM every 8 tubes halves this loss ($-$0.047) at an estimated 2.68\x (\cref{sec:supp_svqa}). DTD loses even more on this model ($-$0.128), so the larger model is more sensitive to token dropping as well.

\subsection{Single-stream end-to-end}
\label{sec:e2e}

\begin{figure}[t]
  \centering
  \includegraphics[width=0.72\linewidth]{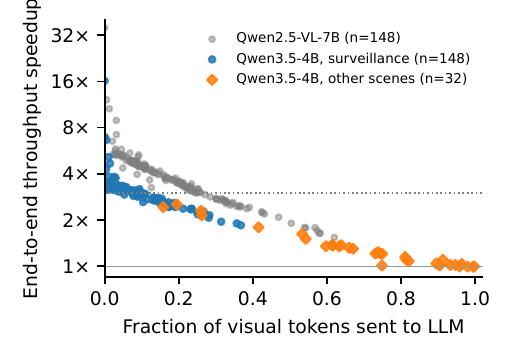}
  \vspace{-3mm}
  \caption{\textbf{The gain follows how much of the frame changes.} Per-video throughput gain versus the fraction of visual tokens sent to the LLM (equal to the dirty fraction in the default configuration): 148 MEVA videos per model, and 32 egocentric, sports, movie, instructional, and screen videos (Qwen3.5-4B, orange).}
  \label{fig:e2e}
  \vspace{-3mm}
\end{figure}

On a single stream, \sys cuts the median P50 time per tube of Qwen3.5 from 38.7\,ms to 11.9\,ms (\cref{tab:e2e}, \cref{fig:e2e}).
The per-video throughput gain has a median of 3.18\x (sustainable rate 52$\rightarrow$162\,fps), and 145 of 148 videos gain at least 2\x.
The gain falls as the fraction of tokens sent grows, from 3.32\x on the quietest videos to 1.90\x above 0.3.
The same curve continues on 32 videos of the other five scene types of \cref{sec:motivation} (\cref{fig:e2e}, orange): screen recordings gain 2.29\x, instructional video 1.38\x, and movies 1.26\x (medians), close to the bounds of \cref{tab:bound}, while egocentric and sports video, where nearly every unit changes, gain 1.04\x and 1.02\x.
No video runs slower than full computation by more than 0.7\%, because a tube in which every unit changes costs about one full pass.
On a quiet scene, the 11\,ms per tube splits into 1.9\,ms of preprocessing and detection, 3.3\,ms of ViT, and 6.4\,ms of LLM, all close to their fixed costs.
Larger models gain more (3.53\x on Qwen3.5-9B), because the per-token cost grows faster than the fixed cost.
The executor matters as much as the skipped work: the same computation gains 1.10\x on the HF eager path, 2.99\x with CUDA graphs, and 3.29\x with fusion (\cref{sec:supp_ablation}); a question then takes 7\,ms to the first token and 6\,ms per decoded token.

\subsection{Speed--accuracy knob}
\label{sec:knob}
% Tab.~\ref{tab:e2e} 与 Fig.~\ref{fig:e2e} 在此定义，落到第 7 页
\begin{table}[t]
\centering\small\setlength{\tabcolsep}{3pt}
\caption{\textbf{\sys more than triples median single-stream throughput} on 148 MEVA videos (50 tubes each, default configuration). P50/P99: medians over videos. Per-video gain: ratio of mean times per tube.}
\label{tab:e2e}
\vspace{-2mm}
\resizebox{\linewidth}{!}{%
\begin{tabular}{lccc}
\toprule
 & Qwen3.5-4B & Qwen3.5-9B & Qwen2.5-VL \\
\midrule
Tokens sent / full (median) & 0.048 & 0.048 & 0.162 \\
Full: P50 / P99 ms & 38.7 / 42.3 & 52.5 / 57.1 & 103.1 / 121.6 \\
\sys: P50 / P99 ms & 11.9 / 15.9 & 14.6 / 18.6 & 25.6 / 38.7 \\
Per-video gain: median & \textbf{3.18\x} & \textbf{3.53\x} & \textbf{3.76\x} \\
\quad worst video & 1.85\x & 1.96\x & 1.54\x \\
\# videos $\geq$3\x\ / $\geq$2\x\ (of 148) & 102 / 145 & 118 / 147 & 113 / 140 \\
P50 latency reduction & \textbf{69\%} & \textbf{72\%} & \textbf{75\%} \\
Inc.\ ViT only (median) & 1.35\x & 1.35\x & 1.21--1.51\x$^\dagger$ \\
\bottomrule
\end{tabular}}\\[1pt]
{\scriptsize $^\dagger$Range over 4 reference videos.}
\vspace{-3mm}
\end{table}
Periodic refresh lets a deployment choose its operating point (\cref{tab:knob}).
The default trades 1.5\% of the SurveillanceVQA score for 3.18\x, losing nothing elsewhere.
Refreshing the ViT and sending a full frame every 8 tubes narrows the gap to $-$0.021 at 2.53\x; refreshing every 16 tubes does not help. Refresh tubes cost a full pass and raise P99 to 37\,ms, still below the baseline's P50.
Refreshing every 4 tubes adds nothing here but keeps hour-long streams within noise ($-$2.3\% vs.\ $-$7\% for the default, \cref{sec:supp_long}).

\subsection{Single-GPU capacity}
\label{sec:capacity}
\begin{figure}[t]
  \centering
  \includegraphics[width=\linewidth]{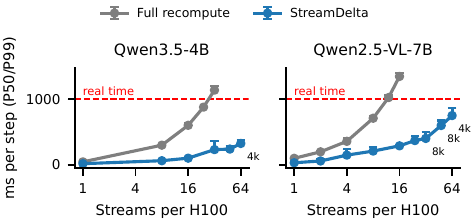}
  \vspace{-3mm}
  \caption{\textbf{One GPU serves 64 real-time streams with \sys.} P50 time per step (bars: P99) versus concurrent streams; a step advances every stream by one tube, so steps below 1000\,ms (dashed) sustain real time. Labels mark reduced contexts (default 8k for Qwen3.5, 16k for Qwen2.5-VL).}
  \label{fig:capacity}
  \vspace{-3mm}
\end{figure}

Batching many streams turns the per-stream savings into capacity (\cref{fig:capacity}).
The baselines' per-stream cost does not fall with batching, which limits one GPU to about 26 Qwen3.5 streams and about 11 Qwen2.5-VL streams.
With \sys, a step of 64 Qwen3.5 streams (4k context) takes 324\,ms at P50 and 381\,ms at P99.
At about 5\,ms per stream, this leaves 2.6--3\x compute headroom.
On Qwen2.5-VL, 64 streams take 748/868\,ms.
The limit is now memory, at about 0.8\,GB per stream, most of it the 24-layer ViT K/V cache; 64 streams fit only with a 4k context.

\subsection{Comparison with prior methods}
\label{sec:baselines}
% Fig.~\ref{fig:capacity} 与 Tab.~\ref{tab:knob} 在此定义（第 7 页右栏正文中），使其落到第 7 页右栏
\begin{table}[t]
\centering\small\setlength{\tabcolsep}{3pt}
\caption{\textbf{Speed--accuracy knob} (Qwen3.5). SurveillanceVQA differences are relative to full computation; speedups are per-video medians over 148 videos.}
\label{tab:knob}
\vspace{-2mm}
\resizebox{\linewidth}{!}{%
\begin{tabular}{lccc}
\toprule
Configuration & SVQA $\Delta$ & Gain & P99 \\
\midrule
\textbf{Default} & $-$0.034 {\tiny[$-$.059,$-$.009]} & \textbf{3.18\x} & 15.9 \\
\,+ ViT \& LLM refresh every 4 & $-$0.019 {\tiny[$-$.040,+.002]} & 2.16\x & 37.2 \\
\,+ ViT \& LLM refresh every 8 & $-$0.021 {\tiny[$-$.043,+.001]} & 2.53\x & 36.8 \\
\,+ ViT \& LLM refresh every 16 & $-$0.038 {\tiny[$-$.061,$-$.016]} & 2.82\x & 36.2 \\
Inc.\ ViT, recompute/8, all tokens & $-$0.004 {\tiny[$-$.021,+.012]} & 1.29\x & 42.4 \\
\bottomrule
\end{tabular}}
\vspace{-3mm}
\end{table}
At equal accuracy, \sys is about twice as fast as either same-executor baseline (\cref{tab:baselines}): on the full SVQA set all three methods lose between 0.027 and 0.043 with overlapping CIs.
\sys is faster than DTD on 147 of 148 videos (median 1.84\x), because DTD always runs the full ViT (13.5\,ms).
It is faster than STC on all 148 videos (median 1.98\x), because STC's cost is fixed: a full ViT every second tube, a key projection over all tokens, and 25\% of tokens always sent.
Sweeping each method's knob does not change the picture (\cref{sec:supp_pareto}): no DTD or STC setting exceeds 1.75\x, whereas \sys runs at 2.6--3.5\x for $\tau$ from 4/255 to 32/255 with nearly constant accuracy.
On Qwen2.5-VL (290-question subset), STC's pruner loses 0.29 points, significantly, whereas DTD and \sys stay within 0.06 of full computation (\cref{sec:supp_q25}).

\subsection{Robot work cells}
\label{sec:robot}
Robots also produce always-on streams, and we test \sys on three real-robot sources: RoboChrono~\cite{robochrono2026}, a streaming benchmark recorded on two dual-arm robots with a fixed head-height camera; ALOHA~\cite{zhao2023aloha}, with two fixed and two wrist cameras; and DROID~\cite{khazatsky2024droid}, with two exterior and one wrist camera.
Because the arm fills much of a close-up view and episodes contain no idle time, about a third of the units change every second even at fixed cameras, and wrist cameras behave like egocentric video (\cref{tab:robot}).
On 24 RoboChrono streams (consecutive episodes of one task), fixed costs weigh more at 640$\times$480 (299 tokens per tube): the single-stream gain is 1.39\x, and batching lets one GPU serve $\geq$96 instead of about 80 real-time streams.
On RoboChrono's 9,718 questions, the incremental ViT alone scores 49.9\% and the default configuration 49.7\% ($p{=}0.35$), against 50.0\% for full computation.
As on SurveillanceVQA, the loss concentrates on quiet episodes (dirty fraction below 0.3: $-$2.5 points, $p{<}0.01$) and on ``what is happening now'' questions ($-$1.2, $p{=}0.03$).
A question-time keyframe removes the former and the refresh knob of \cref{tab:knob} the latter (\cref{tab:robot}).

% Tab.~\ref{tab:baselines} 与 Tab.~\ref{tab:robot} 合为一个浮动体，放在这里定义，使其落到第 8 页
\begin{table}[t]
\centering\small\setlength{\tabcolsep}{3pt}
\caption{\textbf{\sys is about 2\x faster than DTD and STC at similar accuracy} (Qwen3.5-4B; shared executor, eviction, and positions). DTD keeps as many tokens as \sys; STC uses its authors' defaults. SVQA: 7,272 questions. P50: median over 148 videos, from a run separate from \cref{tab:e2e} (11.9\,ms there). ``vs.\ ours'': median per-video time ratio.}
\label{tab:baselines}
\vspace{-2mm}
\resizebox{\linewidth}{!}{%
\begin{tabular}{lcccc}
\toprule
Method & ViT work & SVQA $\Delta$ & P50 ms & vs.\ ours \\
\midrule
DTD-pix~\cite{yao2025timechatonline} & full & $-$0.043 {\tiny[$-$.068,$-$.018]} & 23.0 & 1.84\x \\
STC~\cite{stc2025} & fixed 25\% & $-$0.027 {\tiny[$-$.049,$-$.005]} & 24.1 & 1.98\x \\
\textbf{\sys} & $\propto$ change & $-$0.034 {\tiny[$-$.059,$-$.009]} & \textbf{12.1} & -- \\
\bottomrule
\end{tabular}}
\vspace{2mm}

\centering\small\setlength{\tabcolsep}{3pt}
\caption{\textbf{Robot streams} (Qwen3.5-4B). Top: median per-video dirty fraction at $\leq$640$\times$360 (MEVA: 40 other videos than the 18 at 720p in \cref{tab:bound}). Bottom: RoboChrono main camera at native 640$\times$480-class resolution (299 tokens per tube); capacity at P99 step $\leq$1\,s; accuracy on 9,718 multiple-choice questions.}
\label{tab:robot}
\vspace{-2mm}
\resizebox{\linewidth}{!}{%
\begin{tabular}{llcc}
\toprule
Source & Camera & Videos & Dirty \\
\midrule
MEVA (surveillance) & fixed & 40 & 0.03 \\
RoboChrono~\cite{robochrono2026} & fixed, head height & 80 & 0.33 \\
ALOHA~\cite{zhao2023aloha} & fixed (2) & 80 & 0.36--0.37 \\
DROID~\cite{khazatsky2024droid} & fixed exterior (2) & 80 & 0.30--0.33 \\
ALOHA, DROID & wrist (3) & 120 & 0.76--0.94 \\
\midrule
RoboChrono main camera & & Full & \sys \\
\midrule
\multicolumn{2}{l}{Single stream: P50 ms per tube (gain)} & 16.4 & 11.4 (1.39\x) \\
\multicolumn{2}{l}{Real-time streams per GPU} & $\approx$80 & $\geq$96$^\ast$ \\
\multicolumn{2}{l}{Accuracy, all / current action (\%)} & 50.0 / 51.4 & 49.7 / 50.1 \\
\multicolumn{2}{l}{\quad + keyframe at question time} & & 50.2 / 50.0 \\
\multicolumn{2}{l}{\quad + ViT \& LLM refresh every 8} & & 50.3 / 50.9 \\
\bottomrule
\end{tabular}}\\[1pt]
{\scriptsize $^\ast$Memory-bound: 128 streams do not fit in 80\,GB.}
\vspace{-3mm}
\end{table}

\section{Analysis}
\label{sec:analysis}

We analyze ViT feature noise, cache-history alignment, and errors from incremental encoding and change-only appends; score differences are relative to full Qwen3.5 computation on SurveillanceVQA unless noted.

\subsection{ViT features are a poor change signal}
\label{sec:noise}
Several prior methods compare ViT features across frames~\cite{yao2025timechatonline,stc2025}, but these features fluctuate when pixels do not.
Gaussian noise with $\sigma=0.5/255$, below one 8-bit step, lowers the 5th-percentile cosine between noisy and clean Qwen2.5-VL output tokens to 0.87, and two adjacent tubes of a static background reach only 0.4.
On Qwen3.5, swapping the fp32 Conv3d patch embedding for a mathematically identical linear layer moves individual tokens to a cosine as low as 0.55.

\subsection{Bounded memory needs history alignment}
\label{sec:history}
With superseded-first eviction alone, the cache kept fragments back to $t{=}0$, and the model described objects that had left long ago (a gas station became ``a parking lot full of cars''), losing 0.48 points on spatial questions of a 290-question subset; aligning the window with the baseline's (\cref{sec:append}) brought the subset back to $-$0.008.
Qwen2.5-VL, without textual timestamps, shows no such effect.

\subsection{Two sources of error}
\label{sec:errors}
The two SurveillanceVQA deviations in \cref{tab:acc} have different causes and remedies.
On the ViT side, a clean token keeps the state from when it was last dirty while its neighbors change.
Tightening the detector ($\tau{=}4/255$) or dilating dirty regions only halves this error ($-$0.024, $-$0.022), whereas bounding the staleness removes it: a full recompute every 8 tubes gives $-$0.004 [$-$0.021, +0.012], indistinguishable from a one-frame grid shift (+0.002).

On the LLM side, the error is an information gap rather than stale state.
Change-only append loses less than the incremental ViT alone ($-$0.034 vs.\ $-$0.055) because clean tokens are never re-sent, so their stale states never reach the LLM.
The change-only loss is concentrated on the most static videos: videos with a dirty fraction below 0.08 (4,320 questions) lose 0.06--0.07, whereas those above stay within 0.03 of full computation (\cref{tab:llmgap} in the supplement).
On a near-static video, the recent seconds a question refers to often hold only timestamps.
Refreshing the ViT does not help ($-$0.043), because the LLM still holds old copies of the unchanged regions.

A question-time keyframe ($-$0.029), pooled whole-frame summary tokens ($-$0.027), and a prompt note (\cref{sec:supp_svqa}) all leave the gap open.
It is thus a genuine lack of visual evidence; periodic full frames narrow it at a cost in speed (\cref{tab:knob}), and a cheaper remedy remains open.

\section{Conclusion}
\label{sec:conclusion}

Streaming video LLMs re-encode and prefill every frame, spending computation on unchanged content and limiting real-time serving capacity. \sys reduces this redundant work without training by detecting pixel-level changes, updating only affected ViT regions, and appending only changed tokens at their full-frame multimodal positions; the executor also batches variable-length appends across streams. On fixed-camera Qwen3.5 streams, \sys delivers 3.2--3.5\(\times\) per-video speedups and serves 64 real-time streams on one H100, with statistically unchanged accuracy on four of five benchmarks. Speedups are largest on mostly static streams and smaller in highly dynamic scenes. Future work includes cheaper no-change detection and compressed ViT K/V caching. Overall, \sys shows that change-driven computation can turn temporal redundancy into practical throughput gains for always-on streaming video LLMs.

% \sys makes the cost of a streaming video LLM follow the change in the scene. On fixed-camera streams, this yields per-video speedups of 3.2--3.5\x on Qwen3.5 and 64 real-time streams per GPU, without training and with accuracy statistically unchanged on four of five benchmarks.

% The gain is bounded by the content: it falls below 2\x above a dirty fraction of 0.3 and to about 1\x on egocentric, wrist-camera, and sports video (\cref{fig:e2e}).
% ViT reuse is approximate, but a full recompute every 8 tubes removes its error; change-only append loses 1.5--3\% (4B, two judges) to 4\% (9B) of the full SurveillanceVQA score, mostly on near-static streams, as on quiet RoboChrono episodes (\cref{sec:errors,sec:robot}); periodic refresh halves this gap but does not close it.
% Hour-long streams need a refresh every 4 tubes (2.16\x, \cref{sec:supp_long}), and camera vibration defeats the pixel test unless it tolerates small shifts (\cref{sec:supp_robust}).
% A cheap ``nothing changed'' signal and a compressed ViT K/V cache are natural next steps.

{
    \small
    \bibliographystyle{ieeenat_fullname}
    \bibliography{main}
}

% Supplementary material (remove from the submission PDF before uploading the main paper)
\clearpage
\setcounter{page}{1}
\maketitlesupplementary
\appendix

\section{Implementation details}
\label{sec:supp_impl}
\begin{figure}[h]
\begin{framed}
\vspace{-2mm}
\small\begin{enumerate}[leftmargin=*,itemsep=0pt,topsep=2pt,label=\arabic*:]
\item $D \leftarrow \{r : \max_{p\in r} d_k(p) > \tau\}$ \hfill $\triangleright$ \cref{eq:detect}
\item $\hat x_r \leftarrow x_k|_r$ for all $r\in D$ \hfill $\triangleright$ update references
\item if $k \bmod R = 0$ (optional): $D \leftarrow$ all regions
\item ViT: recompute patches of $D$ through all layers, attending to cached K/V; write back K/V and outputs \hfill $\triangleright$ \cref{eq:incvit}
\item evict: drop entries older than window $W_{\mathrm{h}}$ unless they are the newest copy of their position; then superseded-first if over budget
\item LLM: append [timestamp, vs, tokens of $D$ at their $(t,h,w)$, ve], padded to the next bucket, by replaying one captured graph
\item on a question: snapshot GDN states, append question, decode, restore
\end{enumerate}
\vspace{-3mm}
\end{framed}
\vspace{-4mm}
\caption{\textbf{Per-tube procedure} of \sys for one stream. Step 3 is the optional periodic refresh (\cref{sec:knob}).}
\label{alg:step}
\vspace{-3mm}
\end{figure}

\paragraph{Correctness checks.}
\begin{itemize}[leftmargin=*,itemsep=1pt,topsep=2pt]
\item Our token sequences and 3-D positions match the HF processor exactly.
\item Streaming logits match a one-shot HF forward pass to within 0.19 (bf16).
\item With every unit marked dirty, the incremental ViT is bit-identical to full computation.
\item Graph and eager ViT outputs agree to a mean cosine of 0.99995.
\item The graph LLM matches the HF path to a logit difference of at most 0.38, including during eviction, and generates identical text.
\item Operator fusion changes logits by at most 0.13, and batched execution matches single-stream execution to a logit difference of at most 0.5, both with identical argmax.
\end{itemize}
\paragraph{Baselines.}
\begin{itemize}[leftmargin=*,itemsep=1pt,topsep=2pt]
\item \emph{DTD.} The threshold is calibrated on 8 videos so that the keep ratio equals ours: a cosine of 0.732 for features, or a 32-px L1 difference of 4.87 for pixels.
\item \emph{STC.} We follow the authors' code defaults: a reference every 2 tubes, 25\% dynamic tokens chosen by layer-0 key cosine and shared across layers, and dual-anchor pruning with $\alpha{=}0.5$ that keeps 25\% of tokens.
\item In every baseline, kept tokens retain their own positions and use the same eviction as ours.
\end{itemize}

\section{Qwen2.5-VL details}
\label{sec:supp_q25}
\paragraph{End-to-end.}
On 148 videos, the full pipeline takes 103\,ms per tube and \sys takes a median of 25.6\,ms.
The aggregate gain is 3.51\x (per-video median 3.76\x), and 113 of 148 videos reach at least 3\x.
\paragraph{Same-executor comparison} (290 questions, full = 2.280).
\begin{itemize}[leftmargin=*,itemsep=1pt,topsep=2pt]
\item DTD-feat: $-$0.024; DTD-pix: $-$0.027; \sys: $-$0.057.
\item STC-Cacher: +0.001; STC: $-$0.291 [$-$0.420, $-$0.168].
\item Speed (4 reference videos): DTD is 1.46--3.17\x slower than \sys. STC is a constant 1.79\x faster than full computation, and is 6\% faster than \sys on the busiest of the four videos.
\end{itemize}

\section{SurveillanceVQA variants}
\label{sec:supp_svqa}
\begin{table}[h]
\centering\small\setlength{\tabcolsep}{4pt}
\caption{\textbf{Where change-only append loses accuracy} (Qwen3.5, SurveillanceVQA, $\Delta$ vs.\ full, by the video's dirty fraction). ``+ note'' adds a prompt sentence saying that only changed regions are shown, and is compared with full computation plus the same note.}
\label{tab:llmgap}
\vspace{-2mm}
\begin{tabular}{lrcc}
\toprule
Dirty fraction & Questions & Change-only & + note \\
\midrule
$<$0.03 & 1656 & $-$0.069 & $-$0.153 \\
0.03--0.08 & 2664 & $-$0.060 & $-$0.099 \\
0.08--0.20 & 1836 & +0.024 & $-$0.024 \\
$\geq$0.20 & 1116 & $-$0.015 & $-$0.023 \\
\midrule
All & 7272 & $-$0.034 & $-$0.081 \\
\bottomrule
\end{tabular}
\vspace{-3mm}
\end{table}

All variants are compared with full computation (2.230) on the 7,272-question set:
\begin{itemize}[leftmargin=*,itemsep=1pt,topsep=2pt]
\item ViT side: inc.\ ViT $-$0.055; $\tau{=}4$ $-$0.024; dilation by one unit $-$0.022; recompute every 8 tubes $-$0.004; dilation plus recompute $-$0.009.
\item Change-only, history window of 45 tubes: $-$0.034; with ViT recompute every 8 tubes, $-$0.043.
\item Change-only with markers: question-time keyframe $-$0.029; pooled summary tokens $-$0.027.
\item Prompt note: change-only with note +0.082; with note and 60 summary tokens +0.074; full computation with note +0.163. A note that the stream is delta-encoded raises the score only because it lengthens answers (73 vs.\ 63 words), which the judge rewards; with the same note, change-only still trails full computation by 0.081 [$-$0.108, $-$0.053].
\item Same-executor baselines: DTD-pix $-$0.043 [$-$0.068, $-$0.018]; STC $-$0.027 [$-$0.049, $-$0.005]. On a 290-question subset (Qwen3.5): DTD-feat $-$0.020, DTD-pix $-$0.018, STC-Cacher $-$0.002, STC +0.028, \sys $-$0.005 (CIs about $\pm$0.12, $\pm$0.05 for STC-Cacher).
\item Qwen3.5-9B (full computation 2.371): inc.\ ViT $-$0.043 [$-$0.062, $-$0.025]; default $-$0.094 [$-$0.120, $-$0.067], by video dirty fraction $<$0.03 / 0.03--0.08 / 0.08--0.20 / $\geq$0.20: $-$0.107 / $-$0.146 / $-$0.043 / $-$0.033; ViT \& LLM refresh every 8 tubes $-$0.047 [$-$0.071, $-$0.023]. DTD-pix on the same model: $-$0.128 [$-$0.155, $-$0.102]; \sys minus DTD: +0.034 [+0.013, +0.055]. Its speed (2.68\x, median per video) is estimated from the clean default run by charging one full-computation tube every 8 tubes; the same estimate gives 2.46\x on Qwen3.5-4B, where 2.53\x is measured.
\end{itemize}

\section{Re-numbering positions after eviction}
\label{sec:positions}
After eviction, surviving tubes can keep their original temporal positions, as proposed for vLLM's streaming sessions, or be compacted.
With keys stored before rotation, compaction only rewrites a position table.
The better choice depends on the position encoding.
Under Qwen2.5-VL's absolute-time M-RoPE, compaction gains 4--6 points on CG-Bench videos longer than 30 minutes, whose positions otherwise exceed the training range (significant at 8k, 16k, and 32k budgets).
It is neutral at 10--30 minutes and costs 1.4 points on MLVU videos shorter than 10 minutes.
With Qwen3-VL's textual timestamps it has no effect at any duration, so \sys keeps original positions.

\section{Negative results}
\label{sec:supp_negative}
Before history alignment (\cref{sec:history}), sending the current frame at question time, periodic full frames, and expanding dirty tokens to rows or boxes all failed to fix the stale-history loss ($-$0.35 to $-$0.54 on spatial questions).
Pipelining the ViT and the LLM on two CUDA streams slows a tube from 22--57\,ms to 58--100\,ms, because both stages nearly saturate the SMs and the overlap adds a host synchronization.
Compiling the whole LLM step with \texttt{torch.compile} is slower than graph capture, because of graph breaks and recompilation at variable-length boundaries.
Fusing the ViT is 1.3--1.5\x faster but moves individual tokens to a cosine as low as 0.55 (\cref{sec:noise}), so we keep the unfused ViT, on which our accuracy is measured.

\section{Feature error of the incremental ViT}
\label{sec:supp_stale}
We run the incremental ViT and full computation side by side on 13 MEVA videos (150 tubes each, $\tau{=}8/255$) and compare every merged output token with its full-computation counterpart, grouped by how many tubes have passed since the token was last recomputed (\cref{tab:stale}).
The deviation appears as soon as a token turns stale and then saturates within about 8 tubes; it does not keep growing over the 150 tubes.
For scale, full computation itself gives a mean cosine of only 0.933 (P5 0.71) between two adjacent tubes on tokens whose pixels did not cross the threshold (\cref{sec:noise}).
A full recompute every 8 tubes caps the age and raises the mean cosine of stale tokens to 0.90--0.94.
\begin{table}[h]
\centering\small\setlength{\tabcolsep}{4pt}
\caption{\textbf{Cosine between incremental and full ViT output tokens} by tubes since last recompute (Qwen3.5, 13 videos; P5: median over videos of the per-video 5th percentile).}
\label{tab:stale}
\vspace{-2mm}
\begin{tabular}{lcccccc}
\toprule
Age (tubes) & 0 & 1 & 2--3 & 4--7 & 8--31 & $\geq$32 \\
\midrule
Mean & 0.963 & 0.906 & 0.889 & 0.881 & 0.872 & 0.868 \\
P5 & 0.84 & 0.63 & 0.59 & 0.58 & 0.57 & 0.58 \\
\midrule
Refresh/8: mean & 0.992 & 0.938 & 0.913 & 0.904 & -- & -- \\
\bottomrule
\end{tabular}
\vspace{-3mm}
\end{table}

\section{Robustness of change detection}
\label{sec:supp_robust}
Real cameras add compression, sensor noise, exposure changes, and vibration.
We apply each to 19 MEVA videos (120\,s, 720p) and report the median dirty fraction and the cost-model bound of \cref{eq:cost} (\cref{tab:robust}); these numbers measure speed only.
Sensor noise, exposure flicker, and a slow 20\% brightness ramp barely change the dirty fraction, because the threshold sits above them and per-region references absorb slow drift only when it accumulates.
H.264 at typical camera bitrates (1--4\,Mbps at 720p) costs little, whereas 500\,kbps blocking artefacts double the dirty fraction; raising $\tau$ to 16/255 restores it, and \cref{fig:pareto} shows no measurable accuracy cost of that threshold on uncompressed video.
Camera vibration of $\pm$2\,px defeats the detector, because every edge moves.
Comparing each patch with the best of the reference shifted by up to 4\,px recovers most of the gain and leaves static video unchanged; we have not measured its accuracy, since clean tokens then keep features of slightly shifted content.
\begin{table}[h]
\centering\small\setlength{\tabcolsep}{4pt}
\caption{\textbf{Change detection under camera effects} (Qwen3.5 units, median over 19 videos).}
\label{tab:robust}
\vspace{-2mm}
\resizebox{\linewidth}{!}{%
\begin{tabular}{lcc}
\toprule
Condition & Dirty & Bound \\
\midrule
Original stream & 0.062 & 3.80\x \\
Gaussian noise, $\sigma{=}2/255$ & 0.065 & 3.76\x \\
Exposure flicker, gain $\pm$2\% per frame & 0.067 & 3.74\x \\
Brightness ramp, +20\% over 120\,s & 0.082 & 3.58\x \\
H.264 4\,Mbps / 1\,Mbps & 0.060 / 0.115 & 3.82\x\ / 3.27\x \\
H.264 500\,kbps & 0.256 & 2.39\x \\
\quad $\tau{=}12$ / $16$ & 0.101 / 0.060 & 3.39\x\ / 3.82\x \\
Jitter $\pm$2\,px & 0.759 & 1.22\x \\
\quad shift-tolerant detection & 0.117 & 3.25\x \\
\bottomrule
\end{tabular}}
\vspace{-3mm}
\end{table}

\section{Hour-long streams}
\label{sec:supp_long}
MEVA records each camera in 5-minute clips with gaps, so no annotated clip has an hour of continuous history.
For 16 SurveillanceVQA clips (8 cameras) we prepend the 11 preceding same-day clips of the same camera (55\,min of video, with recording gaps) and ask the clip's time-local questions at their original offsets, now after 3,300--3,600 tubes; the same 954 questions after the 5-minute stream serve as the paired reference (\cref{tab:long}).
After 5 minutes the default configuration matches full computation on these questions; after an hour it loses 7\%, mostly on temporal and summary questions.
Sending a full frame every $R$ tubes, with the ViT recomputed exactly on that tube, recovers accuracy steadily as $R$ shrinks; at $R{=}4$ the loss is 2\% and within noise, at 2.16\x (measured on the 148 timing videos like \cref{tab:knob}).

To find what the refresh provides, we score each variant by the likelihood it assigns to the full-computation answer, a judge-free measure that resolves differences of 0.002 nats on five streams.
Recomputing the ViT without sending the frame does nothing, and sending a full frame of incrementally computed features gives half the benefit of an exact one.
A full frame that enters only the GDN state, or only the attention cache, does nothing either; nor does a question-time keyframe, or a rolling refresh that re-sends the least recently sent positions so that no copy is older than the history window.
Re-sending only the tokens whose exact feature has drifted from the cached copy helps per token sent, but less than a full frame.
What the model needs over long streams is thus a recent complete, exactly encoded view that passes through the whole LLM; we suspect the recurrent GDN state, which summarizes the whole hour of sparse appends and is never evicted, makes the error grow with stream length, but have not isolated it.
For hour-scale deployments we recommend $R{=}4$ (2.16\x) or, accepting a 3\% loss, $R{=}8$ (2.53\x).
\begin{table}[h]
\centering\small\setlength{\tabcolsep}{3pt}
\caption{\textbf{Hour-long streams} (Qwen3.5-4B, 16 streams, 954 time-local questions; $\Delta$ vs.\ full computation after the same history; 95\% CIs). Speed: median per-video speedup on the 148 timing videos.}
\label{tab:long}
\vspace{-2mm}
\resizebox{\linewidth}{!}{%
\begin{tabular}{lccc}
\toprule
Configuration & Speed & 5\,min & 60\,min \\
\midrule
Full computation (score) & 1\x & 2.281 & 2.180 \\
Default & 3.18\x & +0.002 {\tiny[$-$.07,+.07]} & $-$0.161 {\tiny[$-$.24,$-$.09]} \\
Full frame every 16 & 2.82\x & +0.001 {\tiny[$-$.07,+.07]} & $-$0.121 {\tiny[$-$.19,$-$.05]} \\
Full frame every 8 & 2.53\x & +0.020 {\tiny[$-$.04,+.08]} & $-$0.073 {\tiny[$-$.14,$-$.00]} \\
Full frame every 4 & 2.16\x & +0.015 {\tiny[$-$.04,+.08]} & $-$0.051 {\tiny[$-$.11,+.01]} \\
\bottomrule
\end{tabular}}
\vspace{-3mm}
\end{table}

\section{Judge validation}
\label{sec:supp_judge}
SurveillanceVQA answers are open-ended, so our main accuracy metric depends on an LLM judge.
We check it in three ways on all 7,272 questions (\cref{tab:judges}).
\emph{Repeatability:} re-judging the full-computation answers gives 2.230 again ($-$0.0003); 98.6\% of the per-dimension scores are identical.
\emph{Scale:} without video, Qwen3.5-4B mostly declines to answer and scores 0.857; told to guess anyway, it scores 0.341, because the judge penalizes confabulation.
The part of the score that depends on the video is thus 1.4--1.9 points, of which the default configuration loses 2--2.5\%.
\emph{A second judge from another model family:} Gemma-4-31B-it~\cite{gemma4} (FP8 weights) scores the same answers with the same prompts.
It rates the default loss about twice as large ($-$0.061, 3.1\% of its full score), but agrees on every qualitative conclusion: the incremental ViT with a recompute every 8 tubes is lossless under both judges, DTD loses the most, STC and \sys are within each other's CIs, and the per-question differences of the two judges correlate at 0.72--0.77.
\begin{table}[h]
\centering\small\setlength{\tabcolsep}{3pt}
\caption{\textbf{Two judges} (Qwen3.5-4B answers, 7,272 questions; $\Delta$ vs.\ full computation, 95\% CIs).}
\label{tab:judges}
\vspace{-2mm}
\begin{tabular}{lcc}
\toprule
 & Qwen3-VL-8B & Gemma-4-31B \\
\midrule
Full computation & 2.230 & 1.958 \\
\textbf{\sys} (default) & $-$0.034 {\tiny[$-$.059,$-$.009]} & $-$0.061 {\tiny[$-$.088,$-$.035]} \\
\,+ refresh every 8 & $-$0.021 {\tiny[$-$.043,+.001]} & $-$0.046 {\tiny[$-$.071,$-$.022]} \\
Inc.\ ViT, all tokens & $-$0.055 {\tiny[$-$.076,$-$.034]} & $-$0.057 {\tiny[$-$.080,$-$.034]} \\
\,+ recompute every 8 & $-$0.004 {\tiny[$-$.021,+.012]} & $-$0.000 {\tiny[$-$.018,+.018]} \\
DTD-pix & $-$0.043 {\tiny[$-$.068,$-$.018]} & $-$0.081 {\tiny[$-$.108,$-$.053]} \\
STC & $-$0.027 {\tiny[$-$.050,$-$.005]} & $-$0.035 {\tiny[$-$.060,$-$.010]} \\
No video (declines) & $-$1.373 & $-$1.444 \\
No video (guesses) & $-$1.889 & $-$1.812 \\
\bottomrule
\end{tabular}
\vspace{-3mm}
\end{table}

\section{Where the speedup comes from}
\label{sec:supp_ablation}
\Cref{tab:ablation} times the same 13 MEVA videos (tubes 30--80\,s, Qwen3.5-4B) on three executors.
In the HF eager implementation, kernel launches dominate and skipping work buys only 1.10\x.
CUDA graphs turn the same incremental computation into 2.99\x, and operator fusion, which also speeds up the baseline, into 3.29\x.
Batching then amortizes the remaining fixed cost across streams, to about 5\,ms per stream at 64 streams (\cref{sec:capacity}).
All runs were bracketed by a fused-baseline control (39.8 and 39.4\,ms vs.\ 38.7\,ms in the main run).

Answering a question costs little in either system (\cref{tab:ablation}, bottom; 6 videos after 60 tubes, 32-token question): the snapshot, question prefill, and first token take 7.1\,ms with \sys and 7.7\,ms with full computation, decoding takes 6.1 vs.\ 6.8\,ms per token, and restoring the state 0.3\,ms; \sys is slightly faster because its cache is shorter (3.9k vs.\ 54k entries).
\begin{table}[h]
\centering\small\setlength{\tabcolsep}{4pt}
\caption{\textbf{Stage ablation and question latency} (Qwen3.5-4B, P50 ms, medians over videos).}
\label{tab:ablation}
\vspace{-2mm}
\begin{tabular}{lcccc}
\toprule
Executor & Full & Inc.\ ViT & + change-only & Gain \\
\midrule
HF eager & 64.6 & -- & 58.6 & 1.10\x \\
CUDA graphs & 44.1 & 33.6 & 14.5 & 2.99\x \\
\,+ operator fusion & 38.5 & 28.1 & 11.7 & 3.29\x \\
\midrule
Question & \multicolumn{2}{c}{Full} & \multicolumn{2}{c}{\sys} \\
\midrule
Time to first token & \multicolumn{2}{c}{7.7} & \multicolumn{2}{c}{7.1} \\
Decode per token & \multicolumn{2}{c}{6.8} & \multicolumn{2}{c}{6.1} \\
\bottomrule
\end{tabular}
\vspace{-3mm}
\end{table}

\section{Speed--accuracy trade-off}
\label{sec:supp_pareto}
\begin{figure}[h]
\centering
\includegraphics[width=0.9\linewidth]{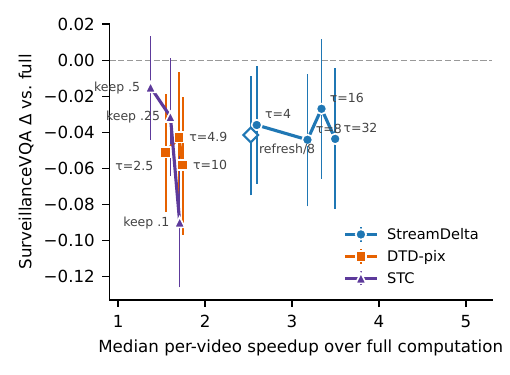}
\vspace{-3mm}
\caption{\textbf{Speed--accuracy trade-off} (Qwen3.5-4B). Error bars: 95\% CIs of the SurveillanceVQA difference to full computation.}
\label{fig:pareto}
\vspace{-3mm}
\end{figure}

\Cref{fig:pareto} sweeps the main knob of every method: the detection threshold $\tau$ of \sys, the pixel threshold of DTD, and the fraction of tokens STC's pruner keeps.
Accuracy is measured on half of SurveillanceVQA (74 videos, 3,348 questions, same judge) and speed on all 148 timing videos, each with its own same-run baseline.
\sys is faster than every baseline setting at every threshold, and its accuracy hardly depends on $\tau$ between 4/255 and 32/255, while speed rises from 2.6\x to 3.5\x.
DTD stays at or below 1.74\x at every threshold because it always runs the full ViT, and STC at or below 1.71\x; STC's most accurate setting (keep 50\%) loses only 0.015 but runs at 1.37\x.
We keep $\tau{=}8/255$ as the default because it was validated on all five benchmarks.

\end{document}